\documentclass[conference,10pt]{IEEEtran}
\IEEEsettextheight{1in}{1.10in}
\IEEEsettopmargin{t}{1in}
\usepackage{amsmath, amssymb, graphicx, booktabs, tabularx, cite, flushend, hyperref, enumitem, xcolor}
\hypersetup{hidelinks}

\begin{document}
\title{Antenna Mesh Graph Surrogate for Knowledge Transfer Across Substrates and Structures}

\author{\IEEEauthorblockN{Anahita Asadi, Danilo Erricolo, and Inna Partin-Vaisband}
\IEEEauthorblockA{Department of Electrical and Computer Engineering\\
University of Illinois Chicago, Chicago, IL 60607, USA\\
\{aasadi5, derric1, vaisband\}@uic.edu}
}

\maketitle

\begin{abstract}
Neural network (NN) surrogates speed up antenna design, but existing models only predict reflection, directivity, or radiated power at one frequency or for a single structure, often from pixel grids or structure-specific parameters.
This work proposes a single graph representation of HFSS surface meshes to predict the complex reflection response $\mathbf{S}_{11}(f)$ and far-field polarization $\mathbf{E}_\infty(f;\theta;\phi)$ over 5~GHz--15~GHz for dipoles, patches, quasi-Yagis, and inverted-F antennas across different substrates.
Pretrained on three structures and two substrates, graph NNs yield 1.7~\% reflection and 3.8~\% field error, up to 13.8$\times$ and 2.4$\times$ lower than the same model with graph-transformer layers, and adapt to an unseen substrate and structure with up to 8.4$\times$ and 1.8$\times$ fewer simulations, respectively.
The predicted field response supports coherent field combination: antenna orientations selected using the predicted fields in a conducting corner incur less than 0.04~dB loss in received power relative to the optimum.
Accepted power, total efficiency, and peak realized gain follow analytically, with $2.2\times$ to $3.2\times$ lower error than training from scratch on the unseen substrate.
\end{abstract}


\section{Introduction}

Full-wave simulation makes antenna design-space exploration (DSE) expensive \cite{koziel2014antenna}. 
Prior art explores neural network (NN) surrogate models to provide fast inference of simulations.
However, most surrogates are retrained from scratch for each new structure or substrate, requiring many additional simulations.
Geometry-parameterized artificial neural networks (ANNs) are antenna-specific, taking inputs, such as the tuning-arm lengths and heights of a loop antenna \cite{kim2007broadband}. 
Therefore, various antenna structures require different geometric descriptors, such as the driver-to-director spacing of a quasi-Yagi (QY) or the shorting-wall geometry of a planar inverted-F antenna (PIFA).

Planar convolutional neural networks (CNNs) represent different layouts as pixel grids \cite{gupta2023tandem, singh2025rapid}. However, resolving a narrow antenna feed line requires a fine pixel grid across the layout, while exterior views can obscure electrical contacts. For 3D antennas, a planar projection can also obscure electrical connections, such as the shorting pin of a PIFA.
A graph neural network (GNN) instead operates on a surface-mesh graph exported from an electromagnetic simulator such as Ansys HFSS.
GNNs therefore learn operations applicable to meshes of different sizes and connectivity \cite{pfaff2021meshgraphnets}.
%Mesh GNNs are used to predict patch directivity at~5.6 GHz and transfer zero-shot to canonical patches, which are within the convex hull of training shapes \cite{epstein2026physics}. For that, general, powerful, scalable (GPS) graph transformer \cite{gps2023} is used with auxiliary surface-current supervision. 
A general, powerful, scalable (GPS) graph transformer~\cite{gps2023}, trained with auxiliary surface-current supervision, predicts patch directivity at 5.6~GHz and transfers knowledge to canonical patches within the convex hull of the training shapes~\cite{epstein2026physics}.

A pixel-grid CNN pretrained on air-filled patches transfers to another substrate \cite{gupta2025transfer}, but a unified, accurate representation across antenna structures has yet to be established.
% Patch directivity at a single frequency using complex surface currents as auxiliary training targets are also predicted \cite{epstein2026physics}.
Furthermore, no prior surrogate predicts the complex radiated field across frequencies and directions (see Table~\ref{tab:prior}). 
% However, no prior surrogate predicts the phase or polarization of the radiated field (see Table~\ref{tab:prior}). 
In coherent multipath propagation, the complex field response determines how direct and reflected fields combine at the receiver \cite{erricolo2005corner}, motivating their prediction. In this work, the predicted field response is used to select the transmit antenna orientation in a conducting corner. 
\begin{table}[!t]
    \caption{Learned antenna surrogates}
    \vspace{-5pt}
    \label{tab:prior}
    \centering\scriptsize
    \setlength{\tabcolsep}{3pt}
    \begin{tabularx}{\columnwidth}{lllll}
        \toprule
        & \cite{gupta2023tandem,gupta2025transfer} & \cite{singh2025rapid}
        & \cite{epstein2026physics} & \textbf{This work} \\
        \midrule
        Input & Pixel grid & Polygon & Surface mesh & Surface mesh \\
        Antennas & Microstrip & Patch & Patch & \textbf{4 structures} \\
        Band & Multiband & 2~GHz to 3~GHz & 5.6~GHz & 5~GHz to 15~GHz \\
        Reflection & $\mathbf{S}_{11}(f)$ & $\mathbf{S}_{11}(f)$, scalar $Z_{\text{in}}$ & --- & $\mathbf{S}_{11}(f)$ \\
        Radiation & --- & Scalar $P_\text{rad}$ & Scalar directivity & \textbf{$\mathbf{E}_\infty(f;\theta;\phi)$} \\
        Transfer & Substrate & --- & --- & \textbf{Substrate, structure} \\
        \bottomrule
    \end{tabularx}
\end{table}
%
%Nevertheless, in coherent multipath propagation, the relative phases and polarizations of the direct and reflected fields determine how they combine at the receiver, motivating predictions of both complex far-field polarization components. They are later used to select the transmit antenna orientation in a conducting corner.
The contributions are:
\begin{enumerate}[leftmargin=*]
    \item A mesh graph surrogate that predicts with a single representation complex reflection and far-field responses over the full sphere for four antenna structures.
    \item Pretraining on three structures and two substrates that cuts the simulations required for an unseen substrate by up to 8.4$\times$ and for an unseen structure by up to 1.8$\times$.
    \item Evidence that the predicted far-field response supports coherent decisions: orientation choices in a conducting corner lose less than 0.04~dB.
\end{enumerate}
\textcolor{black}{The use of these predicted responses to select matching networks, feed lines, and mounts for a multipath link is reported in a related paper \cite{asadi2026IMS}.}

\section{Methodology}

\subsection{Antenna Meshes and Response Data}

\begin{figure}[t]
    \centering
    \vspace{-5pt}
    \includegraphics[width=\columnwidth]{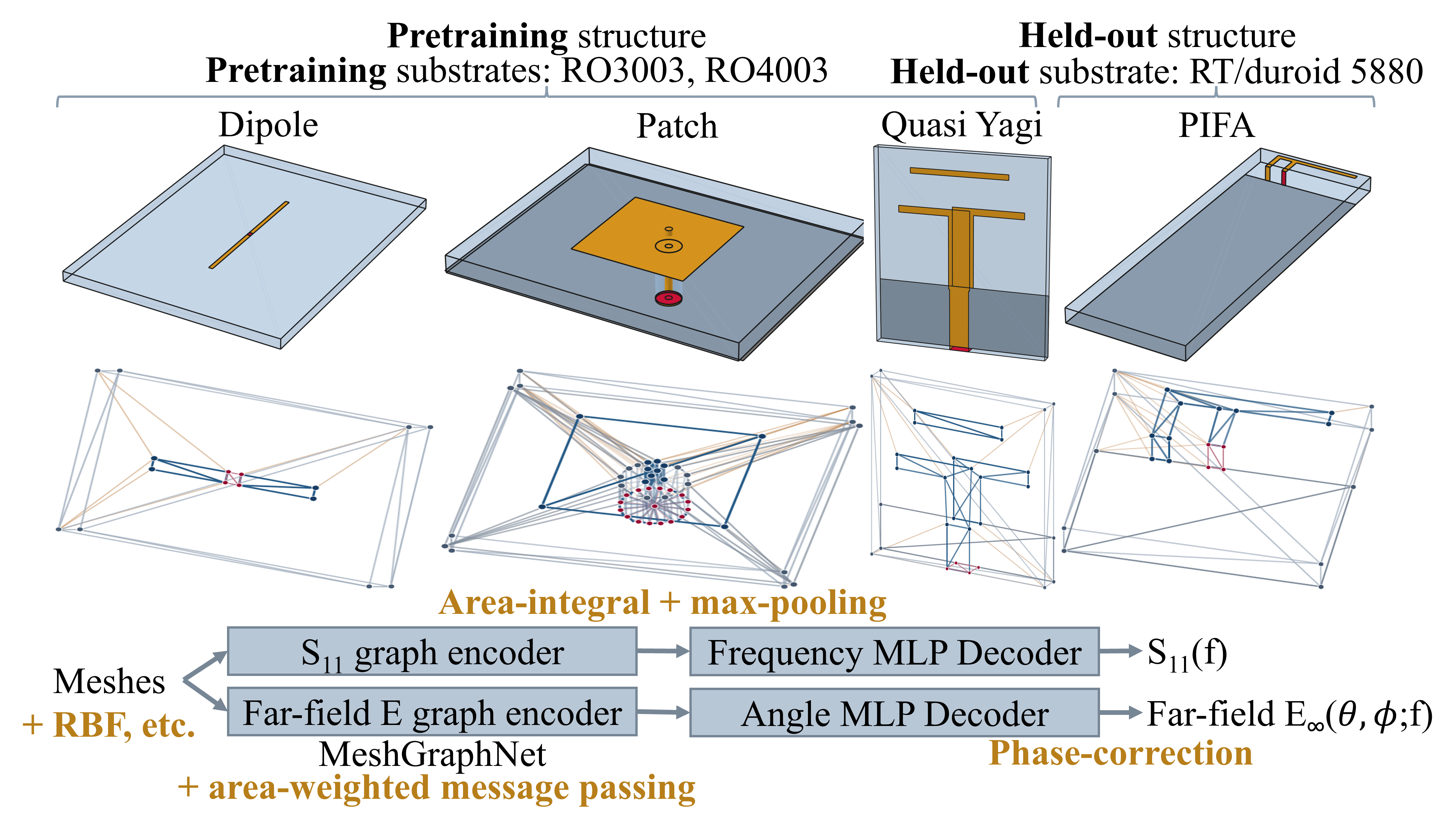}
    \caption{Structures and HFSS CAD surface mesh graphs (upper rows), and the proposed NN architecture (lower row). Orange links join touching objects.}
    \label{fig:pipeline}
\end{figure}

\subsubsection{Meshing}
For every structure and set of dimensions, a nonuniform triangular mesh of the CAD surfaces is exported from Ansys HFSS with fixed tessellation settings. 
Graph nodes correspond to the 3D vertices of triangles that discretize conductor surfaces, dielectric surfaces, and port sheets; graph edges correspond to triangle sides. 
When triangles belonging to different objects touch, their closest pair of vertices is connected by bidirectional graph edges, allowing messages to pass across the contact (Fig.~\ref{fig:pipeline}).

\subsubsection{Response labels}
With time convention $e^{j\omega t}$, the far-zone electric field at distance $r$ in direction $\hat{\mathbf{d}}$ is \cite{balanis2016antenna}
\begin{equation}
    \mathbf E(f,r,\hat{\mathbf{d}}) \simeq
    \frac{e^{-jk_0 r}}{r}\,\mathbf E_\infty(f,\hat{\mathbf{d}}), \qquad
    k_0=\tfrac{2\pi f}{c_0}.
    \label{eq:farfield}
\end{equation}
The radiation target is the distance-scaled complex electric field response, $\mathbf{E}_\infty=E_{\infty,\theta}(f;\theta;\phi)\hat{\boldsymbol\theta} + E_{\infty,\phi}(f;\theta;\phi)\hat{\boldsymbol\phi}$, \textcolor{black}{which has units of volts}.
HFSS labels are generated with 1~W incident power, a 50~$\Omega$ port reference, verified port polarity, and the global coordinate origin $(0,0,0)$ as the far-field phase reference. 
In each HFSS run, the reflection response $S_{11}(f)$ is a complex vector sampled at 401 frequencies, and the far-field response $\mathbf{E}_\infty(f;\theta,\phi)$ is the complex tensor sampled at 21 frequencies over 5~GHz to 15~GHz on a $37\times73$ full-sphere grid with $5^\circ$ spacing. 
This is finer than the ${\approx}10^\circ$ required at 15~GHz for antennas within 24~mm of the phase origin \cite{hansen1988spherical}.

\subsection{Surface-Mesh Surrogate}

\subsubsection{Features}

Encoder and decoder features are listed in Table~\ref{tab:features}.
The $S_{11}$ model only uses the shared features (see the `$\mathbf S$ and $\mathbf E_\infty$' column), while the far-field model uses features from both columns.
Node $i$ has features $\mathbf h_i$ and edge $j\to i$ has features $\mathbf e_{j\to i}$. $\mathbf m_i$ is the conductor flag, $s_i$ port flag, $b_i$ metal-edge flag, and $h_i$ sheet flag. $\varepsilon_{r,i}$ is the relative permittivity of that node.
$\mathbf r_i$ are node coordinates, $\lambda_0$ the reference free-space wavelength, $\mathbf{c}$ the mesh area centroid, $\lambda_{\text{sub}}= \tfrac{\lambda_0}{\sqrt{(1+\varepsilon_r)/2}}$ the effective substrate wavelength, $\varepsilon_r$ the substrate relative permittivity, $d_i$ the shortest path on the mesh from vertex-$i$ to a feed node.

The $\ell$-th gaussian radial basis function (RBF) vectors \cite{schutt2017schnet}, $\gamma_\text{gsn}$, and spherical RBFs \cite{tsai2006sphericalrbf}, $\gamma_\text{sph}$, are
\begin{align}
    \gamma_{\text{gsn}, \ell}(x) = \exp\!\left[-\frac{(x-\mu_\ell)^2}{2\sigma^2}\right], \\
    \gamma_{\text{sph}, \ell}(\hat{\mathbf d}) = \exp\!\left[\kappa
    \bigl(\hat{\mathbf d}\cdot\hat{\mathbf u}_\ell-1\bigr)\right],
\end{align}
where $\hat{\mathbf u}_\ell$ is the center direction of the $\ell$-th spherical RBF, and $\hat{\mathbf d}=(\sin\theta\cos\phi,\sin\theta\sin\phi,\cos\theta)^\mathsf{T}$ is the unit observation direction, with polar angle $\theta$ and azimuth
$\phi$.
For $N\ge 2$ Gaussian centers evenly spaced over $[a,b]$,
\begin{equation}
    \sigma=\frac{b-a}{N-1},
    \qquad
    \mu_\ell=a+(\ell-1)\sigma,\quad \ell=1,\ldots,N,
\end{equation}

\begin{table}[t]
    \centering
    \caption{Encoder and decoder features.}
    \vspace{-5pt}
    \label{tab:features}
    \footnotesize
    \setlength{\tabcolsep}{2pt}
    \renewcommand{\tabularxcolumn}[1]{m{#1}}
    \begin{tabularx}{\columnwidth}{@{}*{3}{>{\centering\arraybackslash}X}@{}}
    \toprule
    Input & $\mathbf S$ and $\mathbf E_\infty$ & $\mathbf E_\infty$ only \\
    \midrule
    Node $\mathbf h_i$
    & \shortstack[c]{%
        $\mathbf m_i$, $s_i$, $\varepsilon_{r,i}$, $h_i$ \\
        $(\mathbf r_i-\mathbf c)/\lambda_0$,\ \\
        $\gamma_{\text{gsn}}\!((\mathbf r_i-\mathbf c)/\lambda_0)$}
    & \shortstack[c]{%
        $b_i$ \\
        $d_i/\lambda_0$, $\gamma_{\text{gsn}}(d_i/\lambda_0)$\\
        $(\mathbf r_i-\mathbf c)/\lambda_{\text{sub}},$\\
        $\gamma_{\text{gsn}}\!((\mathbf r_i-\mathbf c)/\lambda_{\text{sub}})$}
    \\ \midrule
    Edge $\mathbf e_{ij}$
    & \shortstack[c]{%
        $(\mathbf r_i-\mathbf r_j)/\lambda_0,$\\
        $\|(\mathbf r_i-\mathbf r_j)/\lambda_0\|,$\\
        $\gamma_{\text{gsn}}(\|(\mathbf r_i-\mathbf r_j)/\lambda_0\|)$}
    & \shortstack[c]{%
        $\|(\mathbf r_i-\mathbf r_j)/\lambda_{\text{sub}}\|,$\\
        $\gamma_{\text{gsn}}(\|(\mathbf r_i-\mathbf r_j)/\lambda_{\text{sub}}\|)$}
    \\ \midrule
    $\text{MLP}_{\text{query}}$
    & $\mathbf z,\ \gamma_{\text{gsn}}(f)$
    & $\hat{\mathbf d},\ \gamma_{\text{sph}}(\hat{\mathbf d}),\ \mathbf c/\lambda_0$
    \\
    \bottomrule
    \end{tabularx}
\end{table}

\subsubsection{Graph-based encoding} 

Each message-passing block updates the edge states $\mathbf e_{j\to i}$ and node states $\mathbf h_i$ as
\begin{align}
    \mathbf e_{j\to i} &\leftarrow \mathbf e_{j\to i}+\operatorname{MLP}_{\text{edge}}([\mathbf e_{j\to i},\mathbf h_j,\mathbf h_i]),\\
    \mathbf h_i &\leftarrow \mathbf h_i+\operatorname{MLP}_{\text{node}}\Bigl(\Bigl[\tfrac{\sum_{j\in\mathcal N(i)} a_j\,\mathbf e_{j\to i}}{\sum_{j\in\mathcal N(i)} a_j},\,\mathbf h_i\Bigr]\Bigr),
\end{align}
where $a_j=\frac{1}{3\lambda_0^2}\sum_{j \in T} A_T$. $A_T$ is the physical area of triangles $T$ that share the node $j$. The mesh graph embedding is
\begin{equation}
    \mathbf z=[\sum_i a_i\mathbf h_i,\,\max_i \mathbf h_i].
\end{equation}

\subsubsection{Query decoding} 

Once the mesh is encoded, query-conditioned multilayer perceptrons (MLPs) decode angle and frequency queries. 
The field decoder output undergoes an additional multiplication by $\exp(jk_0\hat{\mathbf d}\cdot\mathbf c)$ to shift the phase reference from $\mathbf c$ to the global origin, using the convention of Eq.~\eqref{eq:farfield}.

\section{Experimental Setup}

\subsection{Dataset} 

Across RO3003, RO4003, and RT/duroid 5880, the training pool contains 1{,}000 planar dipoles, 2{,}100 probe-fed rectangular patches, 2{,}400 QYs, and 2{,}400 PIFAs. Each structure also has 200 validation and 200 test pools. 
All frequencies and directions for a design are kept in the same split.

Pretraining uses dipole, patch, and QY designs on RO3003 and RO4003 (training, validation, and test sizes are two-thirds of the reported pool numbers).
The substrate-transfer target is the QY on RT/duroid 5880, and the structure-transfer target PIFA on RO3003 (training, validation, and test sizes are one third of the reported pool numbers each). 

\subsection{Training and error}
With $f_0=10$~GHz, Gaussian RBFs use 16 centers per scalar over $[-0.6,0.6]$ (coordinates), $[-1,1]$ (substrate-scaled coordinates), $[0,0.7]$ (edge lengths), and $[0,2]$ (feed distance), and 32 over $[0.4,1.6]$ for $f/f_0$. Spherical RBFs use 256 Fibonacci-sphere centers.

Encoders have eight 1{,}024-unit message-passing layers with ReLU activation, and decoders two 1{,}024-unit layers with SiLU.

Models are trained on RTX~4090 GPUs with Adam and mean squared error at learning rates $10^{-3}$ (pretraining, scratch) and $5\times10^{-4}$ (fine-tuning, all layers), in batches of 32, checkpointed on validation.
Fine-tuned and scratch models use the same nested training subsets, fixed across seeds, with normalization refitted on them, and validation and test sets are fixed throughout.

The error of test design $i$ is the relative $L_2$ error,
\begin{equation}
    e_i=\frac{\|\hat y_i-y_i\|_2}{\|y_i\|_2},
    \label{eq:relL2}
\end{equation}
over its full complex response grid, averaged over designs and seeds.

\section{Results}

\subsection{Ablations and Comparisons}

The model is trained on source data, transfer-learning is performed by fine-tuning on 50 target designs, and results are detailed in Table~\ref{tab:ablations}.
Removing frequency RBFs increases source-domain errors by over 4$\times$, while removing max pooling increases transfer errors by up to 3.4$\times$ on PIFA. %Differences smaller than the seed spread, such as the compact model, are not significant.
% Differences within the variability across random seeds, as observed for the compact model, do not indicate a clear performance difference.

\textcolor{black}{A prediction takes 90~ms on a RTX 4090 versus $\sim$140~s per HFSS solve ($\sim 1{,}500\times$ speed-up)}
%
%Predicting a single PIFA takes 90~ms on a RTX~4090 versus 138~s
%2.3~min this should be easier to read as the ratio 138 s/0.09 s=1530
%per HFSS solve (speed-up of $\sim$1{,}500$\times$), 
after a one-time cost of 4{,}447 source simulations and \textcolor{black}{$\sim$6~h} per model. The compact model (128 channels, \textcolor{black}{2.9 million vs 83.4 million parameters}) trains in \textcolor{black}{1.11~h}, with errors within the full model's variability across random seeds, except for source-domain reflection.

The mesh also keeps the input small. On the same designs, a 0.25~mm pixel-grid representation of \cite{gupta2023tandem, gupta2025transfer} uses $7\times$ to $85\times$ more nodes and takes 13$\times$ longer per training update than the mesh representation. It requires 23.4~GB of GPU memory for a batch of 4 designs compared with 8.7~GB for 32 designs using the mesh.

To evaluate the GPS backbone used in \cite{epstein2026physics}, the message-passing blocks are replaced with GPS graph-transformer layers while keeping the features, decoder, and training unchanged. Source-domain reflection error increases from 1.7~\% to 23.9~\% (13.8$\times$).
Replacing the query decoder with the fixed-grid MLP used in \cite{epstein2026physics}, which maps the graph embedding $\mathbf z$ directly to the full frequency-angle grid, increases cross-structure field error from 13.1~\% to 27.5~\% (2.1$\times$).

\begin{table}[!ht]
    \caption{Ablations on features and architecture with mean relative $L_2$ error (\%) on complex test responses.}
    \vspace{-5pt}
    \label{tab:ablations}
    \centering
    \footnotesize
    \setlength{\tabcolsep}{1.6pt}
    \begin{tabular*}{\columnwidth}{@{\extracolsep{\fill}}llrrrrrr@{}}
    \toprule
    & & \multicolumn{2}{c}{Source} & \multicolumn{2}{c}{Cross-substrate} & \multicolumn{2}{c}{Cross-structure} \\
    \cmidrule(lr){3-4}\cmidrule(lr){5-6}\cmidrule(l){7-8}
    Variant & Width & $\mathbf{S}$ & $\mathbf{E}$ & $\mathbf{S}$ & $\mathbf{E}$ & $\mathbf{S}$ & $\mathbf{E}$ \\
    \midrule
    Full model & 1024 & 1.7 & 3.8 & 12.7 & 7.0 & 14.6 & 13.1 \\
    \quad Seed std. & & $\pm$0.04 & $\pm$0.07 & $\pm$3.3 & $\pm$0.6 & $\pm$0.8 & $\pm$1.6 \\
    Compact model & 128 & 1.8 & 3.9 & 12.0 & 6.3 & 14.5 & 14.4 \\
    w/ GPS layers & 1024 & 23.9 & 6.5 & 34.7 & 17.0 & 17.2 & 18.5 \\
    w/ fixed grid & 1024 & 2.8 & 7.7 & 12.5 & 13.3 & 20.3 & 27.5 \\
    \midrule
    w/o max pooling & 1024  & 2.9 & 4.4 & 23.2 & 13.5 & 41.0 & 44.3 \\
    w/o position RBFs & 1024  & 1.9 & 4.0 & 23.2 & 11.5 & 17.4 & 14.5 \\
    w/o frequency RBFs & 1024  & 11.7 & 17.1 & 34.9 & 15.3 & 14.3 & 12.5 \\
    \bottomrule
    \end{tabular*}
\end{table}

\subsection{Transfer Learning Cross-substrate and -structure}

\begin{figure}[t]
    \centering
    \includegraphics[width=\columnwidth]{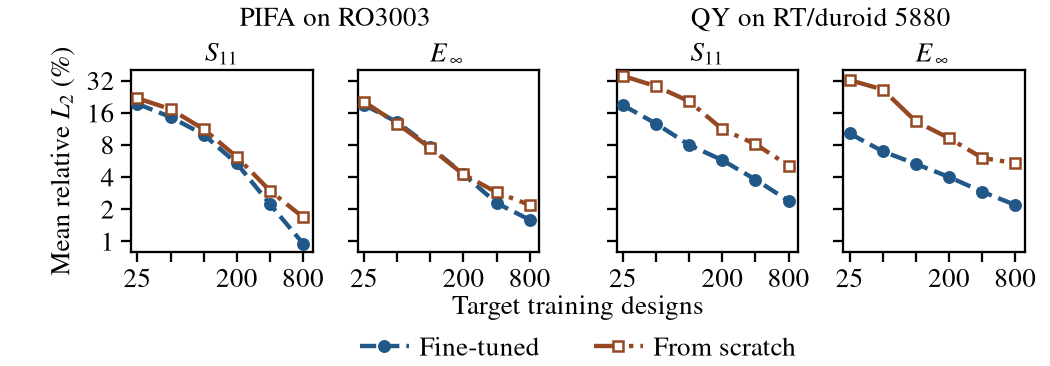}
    \vspace{-10pt}
    \caption{Cross-structure (left) and -substrate (right) relative $L_2$ at each budget.}
    \label{fig:transfer}
\end{figure}

Fig.~\ref{fig:transfer} shows two regimes: (i) for a new substrate, pretraining helps most when data are scarce, and (ii) for a new structure, the gain appears once a few hundred designs are available.

On 50 QYs with a held-out substrate, fine-tuning lowers the mean relative $L_2$ errors of reflection from 28.4~\% to 12.7~\% (reduction of 2.2$\times$) and field from 26.5~\% to 7.0~\% (reduction of 3.8$\times$).
On 800 QYs, the corresponding numbers are 5.1~\% to 2.4~\% (2.1$\times$) and 5.4~\% to 2.2~\% (2.5$\times$).
To reach the field error of training from scratch on 800 designs (5.4~\%), fine-tuning needs $\sim$96 designs (8.4$\times$ fewer), and for reflection, $\sim$242 (3.3$\times$).

For PIFA, from 25 to 200 designs, fine-tuning and training from scratch stay within 1.2$\times$ of each other. At 800 designs, fine-tuning lowers reflection from 1.7~\% to 1.0~\% (1.8$\times$) and field from 2.2~\% to 1.6~\% (1.4$\times$).
Reaching the scratch errors at 800 designs takes $\sim$433 fine-tuning designs for the far-field response (1.8$\times$ fewer) and $\sim$504 for reflection (1.6$\times$).

\subsection{Surrogate Application in Antenna Design}

\begin{figure*}[t]
    \centering
    \vspace{-5pt}
    \includegraphics[width=0.9\textwidth]{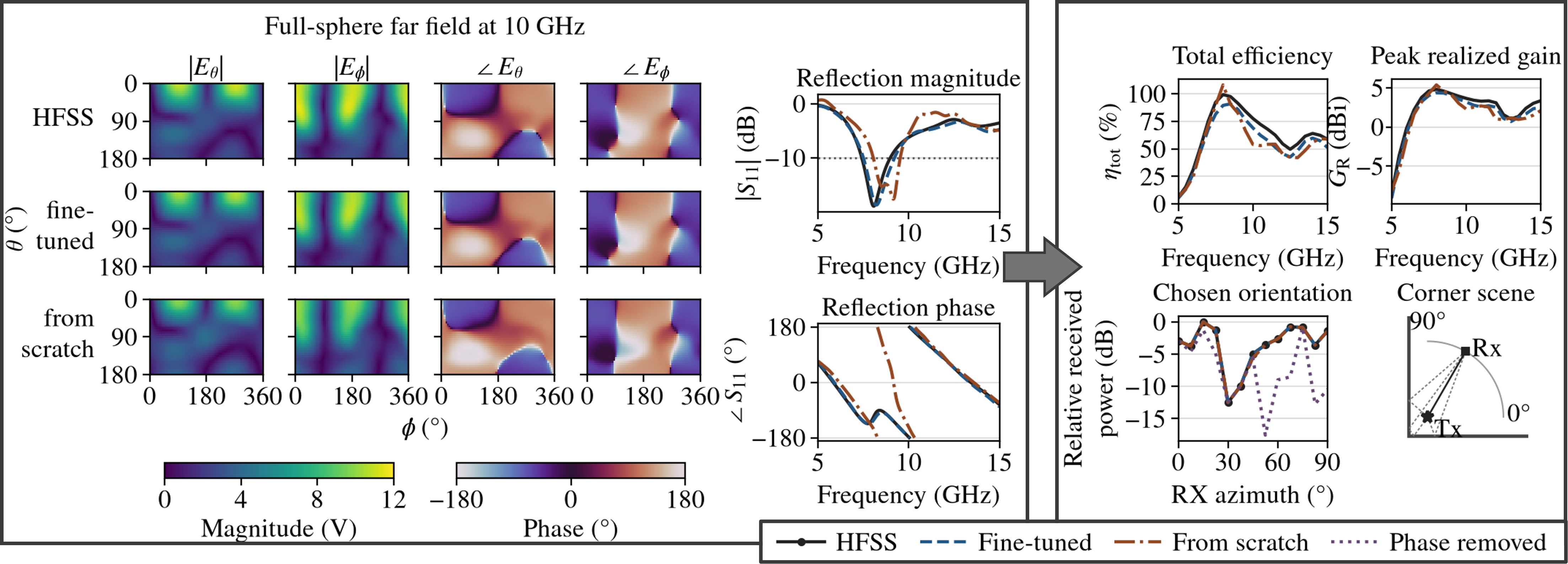}
    \caption{An example of model output on the held-out substrate.
    Left: model outputs, 
    Right: analytically-derived metrics from model outputs.
    Relative received power: HFSS-pattern power for the selected orientations relative to the best power on the receiver ring (10~GHz, vertical receive dipole, 6~m range, 1.5~m height).
    The dotted reflection line marks a $-10$~dB reflection threshold, where $\sim$90~\% of the input power gets into the antenna. 
    % \textcolor{black}{Please replace "Corner power (dB)" with "Relative received power (dB)" to emphasize that ypu are dealing with a relative quantity.}
    }
    \label{fig:response}
\end{figure*}

\subsubsection{Designer Quantities} 

Fig.~\ref{fig:response} shows the test QY with the largest summed error reduction from fine-tuning on 50 designs (reflection from 44.6~\% to 9.1~\% and field from 28.4~\% to 9.9~\%).
Accepted power, total efficiency, and peak realized gain follow from the predicted reflection and field at 1~W incident power \cite{balanis2016antenna}.
Over the test QYs on RT/duroid 5880, fine-tuning reduces their mean relative $L_2$ errors from 19.0~\% to 8.6~\% (2.2$\times$), 15.6~\% to 5.2~\% (3.0$\times$), and 19.9~\% to 6.2~\% (3.2$\times$), respectively, compared with training from scratch.

\subsubsection{Orientation in a Conducting Corner}
\label{subsec:cctest}

% The metrics predicted by prior art cannot tell how direct and reflected fields combine.
For a transmitter facing a right-angle PEC corner \cite{erricolo2005corner}, the direct, two singly reflected, and doubly reflected fields are summed coherently at 234 receivers, and at each of the frequencies the best of six orientations is chosen with each pattern and scored with HFSS.
On the 67 test PIFAs (RO3003), models trained on only 50 PIFAs choose orientations that lose 0.02~dB to 0.04~dB on average, whereas the exact HFSS pattern with its phase removed loses 2.71~dB. This highlights the surrogate capability to accurately predict the far-field phase along its magnitude. \textcolor{black}{See also \cite{asadi2026IMS}.}

\section{Conclusion}

A graph surrogate on HFSS surface meshes predicts complex reflection and far-field responses over 5~GHz to 15~GHz along the full sphere for four antenna structures with one representation.
Pretraining cuts the simulations required for a new substrate by up to 8.4$\times$ and, once a few hundred designs are available, for a new structure by up to 1.8$\times$.
The predicted field response is accurate enough for coherent use, as orientation choices in a conducting corner lose under 0.04~dB.
This makes the pretrained mesh surrogate a starting point for designing new antennas for phase-dependent tasks such as multipath links.

\section*{Acknowledgement}

This work was supported by CogniSense, Center on Cognitive Multi-spectral Sensors, one of seven centers in the Joint University Microelectronics Program (JUMP) 2.0, a Semiconductor Research Corporation (SRC) program sponsored by the Defense Advanced Research Projects Agency (DARPA).

\bibliographystyle{IEEEtran}
\bibliography{refs}
\end{document}